\documentclass[10pt,twocolumn,letterpaper]{article}

\usepackage[pagenumbers]{cvpr} 

\usepackage{xcolor}
\usepackage{colortbl}
\usepackage{xspace}

\newcommand{\TODO}[1]{\textbf{\color{red}[TODO: #1]}}

\newcommand{\ourmethod}{Spotlight-WAM\xspace}
\newcommand{\ourmethodest}{Spotlight-WAM$^{\ast}\xspace$}

\definecolor{cubegreen}{rgb}{0.10,0.50,0.20}
\definecolor{cubered}{rgb}{0.78,0.12,0.10}
\definecolor{platecyan}{rgb}{0.00,0.55,0.62}

\newcommand{\Boldstart}[1]{\vspace{4pt}\noindent\textbf{#1}}

\usepackage{comment}

\definecolor{cvprblue}{rgb}{0.21,0.49,0.74}
\usepackage[pagebackref,breaklinks,colorlinks,allcolors=cvprblue]{hyperref}
\usepackage{pifont}
\usepackage{bibunits}   

\def\confName{CVPR}
\def\confYear{2027}

\title{
Spotlight-WAM: Interaction Grounding for Few-Shot Robot Manipulation
\vspace{-0.5cm}
}

\newcommand{\projectpage}{\href{https://gtk-lab-sw.github.io/SpotlightWAM/}{\texttt{https://gtk-lab-sw.github.io/SpotlightWAM/}}\xspace}

\author{
  Shin-Fang Chng\textsuperscript{\,\ding{41}}\quad
  Hanwen Yang \quad
  Zirui Wang \quad
  Huangying Zhan\textsuperscript{\ddag} \quad
  Yi Xu \\
  Goertek Alpha Labs \quad \\
  \projectpage
}

\newif\ifsupponly
\supponlyfalse         
\newif\ifinsupp
\ifsupponly\AtBeginShipout{\ifinsupp\else\AtBeginShipoutDiscard\fi}\fi
\begin{document}
\twocolumn[{%
  \renewcommand\twocolumn[1][]{#1}%
  \maketitle
  \vspace{-0.8cm}
\begin{center}
  \captionsetup{type=figure}
  \includegraphics[width=\textwidth]{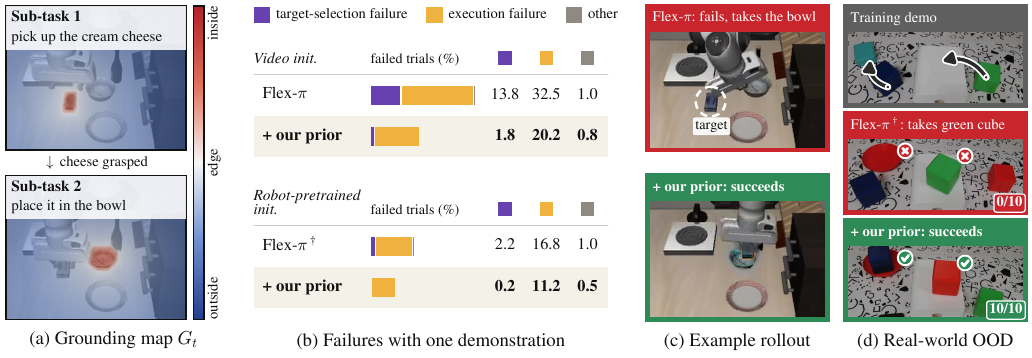}
  \captionof{figure}{\textbf{On one-shot LIBERO, our interaction grounding prior and large-scale robot pretraining yield comparable reductions in failure rate. On a real robot, grounding improves generalization to targets unseen in the demonstration.}
    \textbf{(a)} The grounding map $G_t$ encodes the \emph{per-pixel signed distance} to the active target's boundary. Once the robot grasps the cream cheese, the target switches to the bowl.
    \textbf{(b)} With one demonstration per task and 400 evaluation trials per model, the video-initialized baseline fails in 47\% of trials. Our grounding prior alone lowers the failure rate to 23\%, and robot pretraining alone lowers it to 20\%. Grounding and robot pretraining are complementary, together reducing the failure rate to 12\%.
    \textbf{(c)} Instructed to put the cream cheese in the bowl, Flex-$\pi$ grasps the bowl. With grounding, it places the cream cheese in the bowl.
    \textbf{(d)} The real-robot demonstration uses a green cube and a cyan plate. When the test instruction specifies a red cube and a red plate, the robot-pretrained baseline selects the green cube and succeeds in 0/10 trials. With grounding, the policy completes the instructed task in all 10 trials. $\dagger$ denotes robot-pretrained initialization.
    }
  \label{fig:teaser}
\end{center}

}]
\begingroup\renewcommand\thefootnote{}\footnotetext{\textsuperscript{\ding{41}}Corresponding author: \texttt{shinfangchng.work@gmail.com}.}\footnotetext{\textsuperscript{\ddag}Project lead.}\endgroup
\begin{abstract}


World-action models (WAMs), which jointly predict robot actions and future visual observations, have emerged as a promising approach to robot manipulation. Adapting them to a new robot embodiment or task, however, often requires costly demonstrations. 
With one demonstration per task on LIBERO, we find that nearly 30\% of a video-pretrained WAM’s failures arise from acting on the wrong object or at the wrong stage. We present Spotlight-WAM, which employs \emph{interaction grounding} as a prior to specify what to act on at each stage of the task. The policy takes a signed distance map of the active target as input and predicts future maps jointly with actions. A training-free estimator identifies and tracks the target from the instruction and camera observations, supplying maps for training and deployment. Across standard benchmarks and a real bimanual robot, interaction grounding improves manipulation with as little as one demonstration per task. In the one-shot setting, the prior yields gains comparable to those of large-scale robot pretraining. Grounding and pretraining are complementary, achieving the highest success rate when combined. Moreover, the prior benefits different WAM backbones, remains effective with action-only inference, and improves out-of-distribution generalization.

\vspace{-1em}
\end{abstract}
    
\section{Introduction}
\label{sec:intro}

World-action models (WAMs) couple future visual prediction with action generation, offering a promising paradigm for robot manipulation~\cite{cosmospolicy,dreamzero,egowam,uwm,lingbotva,motus,nativevideoaction,gigaworldpolicy,gr1,gr2,unipi,vpp,vidar,lightwam,lawam,lilawam,fastwam,flexpi,gam}. They leverage the spatiotemporal priors of pretrained video backbones~\cite{dreamzero,flexpi,cosmospolicy}. Unlike vision-language-action models (VLAs) trained with action supervision alone, WAMs jointly learn to predict future observations and actions~\cite{uwm,fastwam}. This joint objective has motivated richer predictions beyond RGB frames, including scene geometry (depth or pointmaps)~\cite{xwam,flexpi,gam}, semantic features~\cite{flexpi}, and motion flow~\cite{egowam}. These predictions are scene-centric, i.e., they describe the scene as a whole irrespective of the task. Each has been shown to improve policy learning, indicating that what a WAM takes as input and predicts as output plays an important role.

These gains, however, require a substantial number of demonstration, which are costly to collect~\cite{dreamzero}. Of practical interest is thus few-shot post-training, with a \emph{small} number of demonstrations per task, as few as one (\emph{one-shot}). Despite recent advances in few-shot learning~\cite{foca, li2026simplevla,li2025controlvlab}, the one-shot setting remains challenging. On LIBERO, FOCA~\cite{foca}, designed for few-shot adaptation, still loses over 40 points from its full-data performance. The other VLAs and WAMs evaluated degrade as well, by varying amounts (\cref{fig:data_regimes}).

This drop in WAMs can be traced to two main types of failure (\cref{fig:teaser}b). In an \emph{execution failure}, the policy acts on the correct target but fails to execute the intended motion. In a \emph{target-selection failure}, it performs a plausible motion on the wrong target or at the wrong stage of the task, e.g., grasping the bowl instead of the object to be placed inside it (\cref{fig:teaser}c). For a one-shot WAM initialized from video pretraining alone, \emph{target-selection failures} account for nearly $30\%$ of all failures. Large-scale robot pretraining reduces their frequency but does not eliminate them (\cref{fig:teaser}b). These persistent failures highlight 
a key challenge for one-shot policies: determining \emph{what to act on}. A single demonstration underspecifies \emph{target} selection, and \emph{scene}-centric prediction targets do not make this choice explicit.



In this paper, we introduce \emph{interaction grounding}, a prior that explicitly specifies \emph{what to act on}. We define the target that the policy should interact with at the current subtask stage as \emph{active target}. A \emph{grounding map} marks this target and switches to the next one as the task progresses (\cref{fig:teaser}a). As a policy input, the map provides target information that a single demonstration underspecifies. As a prediction target, it is generated jointly with actions and complements scene-centric predictions. The map is \emph{task-centric} as it identifies what the task requires the robot to act on at each stage.


In \ourmethod, a signed distance field (SDF) serves as the grounding map, encoding pixelwise distances to the active target's boundary. Our \emph{training-free} target estimator combines pretrained foundation models. Given instructions and camera views, a vision-language model identifies the current subtask, naming its target. A pointing model maps this description to a pixel, and a video segmentation model tracks the target mask. The estimator annotates demonstrations and supplies masks at deployment.

In one-shot experiments with \ourmethod, interaction grounding yields gains comparable to large-scale robot pretraining. The two are also \emph{complementary}, with further improvements when combined. Our grounding prior is \emph{model-agnostic}: its benefits extend to different backbones and persist even without future prediction at inference. Interaction grounding also improves out-of-distribution (OOD) generalization on RoboTwin and a real bimanual robot (\cref{fig:teaser}d). Combined with robot pretraining, \ourmethod outperforms strong VLA and WAM baselines on LIBERO, RoboTwin, and real robot tasks.

In summary, our contributions are:
\textbf{First}, we identify target selection as a key challenge in one-shot policy learning. Target-selection failures account for nearly $30\%$ of all failures in a one-shot WAM initialized from video pretraining alone.
\textbf{Second}, we propose a geometry-anchored interaction grounding prior that explicitly specifies \emph{what to act on} at each task stage.
\textbf{Third}, we develop a training-free estimator that identifies and tracks the active target for demonstration annotation and deployment.
\textbf{Finally}, we show that interaction grounding yields gains comparable to large-scale robot pretraining and generalizes across models and scenes. Combined with robot pretraining, \ourmethod outperforms strong VLA and WAM baselines.








\section{Related Work}
\label{sec:related}

\Boldstart{Vision-language-action (VLA) and world-action models (WAM).}
VLAs such as $\pi_0$~\cite{pi0} and $\pi_{0.5}$~\cite{pi05} map images, language, and robot state to actions. WAMs~\cite{unipi,gr1,uwm,cosmospolicy,dreamzero,fastwam,flexpi} additionally predict future observations, which transfers the priors of video generation backbones to the policy. Subsequent work has enriched what is predicted, from RGB frames to scene geometry~\cite{xwam,flexpi,gam}, semantic features~\cite{flexpi}, motion flow~\cite{egowam} and moving regions~\cite{zhang2025dreamvla}.

We also add a prediction target, but go beyond targets that describe the \emph{whole scene}. Some recent methods, with a similar goal, predict future masks of the robot and all task-relevant objects~\cite{lou2026predicting}, affordance or contact maps~\cite{you2026affordancewam,fan2026aim}, interaction-centric latents~\cite{zhang2026last0}, echoing next-active-object anticipation in egocentric vision~\cite{furnari2017next,dessalene2021forecasting}. In contrast, our map marks only the \emph{active target} of the current stage, and serves as an input to the policy as well as a prediction target.

\Boldstart{Few-shot manipulation learning.}
Adapting a pretrained policy to a new task requires data that are costly to collect. Existing methods reduce this requirement by adding future-oriented latent supervision~\cite{foca}, by adding online reinforcement learning with environment interaction~\cite{li2026simplevla}, by conditioning the policy on demonstration at test time without updating its weight~\cite{vosylius2024instant,sridhar2025ricl}, or by scaling up pretraining, which allows adaptation from one- or five-shot adaptation after over 400k hours of human and robot data~\cite{nvidia2026gr00t}.

We also study post-training from one or five- demonstration, but supply a \emph{prior} in place of additional data. Closest to our work, some methods provide spatial information, as object-centric tokens~\cite{li2025controlvlab} or as end-effector heatmaps that are conditioned on and generated~\cite{li2026spatialvam}, and are evaluated with 5 to 25 demonstrations. In contrast, our map marks the target of the \emph{current stage}, and works as few as \emph{one} demo.

\Boldstart{Target-selection failures.}
Even data-rich policies select the wrong target when scenes or instructions change: they pick a look-alike object or receptacle~\cite{chavan2026what}, replay a familiar trajectory~\cite{chen2026instructions}, or pursue the original target, a failure observed in both VLAs and WAMs~\cite{jiang2026encoded}.
WAMs may also roll out a plausible future of the wrong stage when similar histories call for different next stages~\cite{li2026plausible}. Proposed remedies include appearance prompt~\cite{chavan2026what} and task-state tokens~\cite{li2026plausible}. 

These failures have been studied where demonstrations are abundant. We quantify them in \emph{one-shot} post-training, where a single demonstration hardly resolves causal confusion~\cite{dehaan2019causal}, and address them with a map of the active target.

\Boldstart{Explicit target cues.}
A direct remedy for selecting the wrong target is to mark it explicitly. Cues have progressed from marking task-relevant objects once, for instance with a mask given on the first frame~\cite{maskwam}, to tracking them throughout the episode~\cite{stone2023openworld,fan2025longvla,huang2025roboground}, and then to switching the marked target as the task progresses, typically from the object to its destination using masks~\cite{mei2026hint,lee2026rain,cai2025rocket,huang2026maskharness}, points~\cite{zhong2026gtvla,vecerik2024robotap}, boxes~\cite{jiang2026arwam,wang2026vpvla}, or a gripper-to-target displacement~\cite{tsai2026direct}.
As in recent stage-switched cues, and unlike first-frame cues, our map follows the active target and is updated at every policy call. Our estimator obtains masks by pointing and tracking, as in ROCKET-1~\cite{cai2025rocket}.

Our work differs in how the cue is \emph{represented} and \emph{used} in policy learning. Policies that predict only actions do not forecast it~\cite{stone2023openworld, fan2025longvla, huang2025roboground,wang2026vpvla,zhong2026gtvla, vecerik2024robotap,li2025controlvlab,tsai2026direct,cai2025rocket}. Among models that also predict the future, the cue is forecast as latent features~\cite{jiang2026arwam}, used as a training target~\cite{maskwam, huang2026maskharness}, produced by a separate network~\cite{geng2026trajwam}, or not forecast~\cite{nvidia2026gr00t}. In contrast, our map is 
both \emph{an input and an output}: the model generates future maps explicitly at inference, jointly with actions, so that the actions attend to where the active target will be. It is also a per-pixel signed distance field, where prior cues are binary masks, boxes or points. Distance maps have long been used to encode clicks~\cite{xu2016deep} and boxes~\cite{xu2017deep}, and more recently, targets in manipulation policies~\cite{yan2026attentiondp3,krishna2026ghost}; we compare ours with other distance maps in~\cref{sec:exp:param}. Like the target masks~\cite{maskwam} and end-effector heatmaps~\cite{li2026spatialvam} of prior WAMs, our map is encoded by the frozen video VAE. 

\newcommand{\methodTrainingReference}{\Cref{sec:supp-implementation} of the supplement provides the architecture and training details.}
\section{Method}
\label{sec:method}
\begin{figure*}[t]
  \centering
  \includegraphics[width=\textwidth]{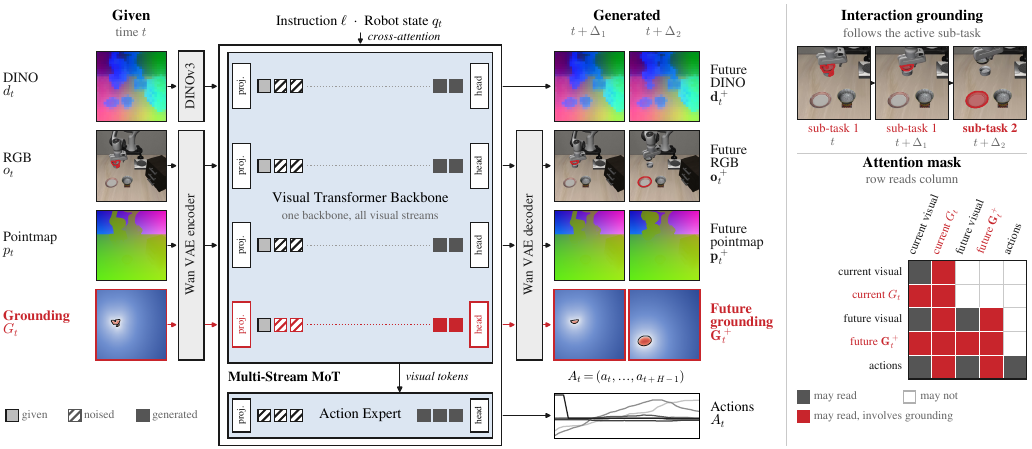}
  \caption{\textbf{Spotlight-WAM.} The grounding map is both an input and a prediction target.
    \emph{Left:} The model receives RGB $o_t$, additional visual streams $\mathbf{V}_t$, and the grounding map $G_t$, encoded by the frozen video VAE, with instruction $\ell$ and robot state $q_t$ entering via cross-attention. It jointly generates the action chunk $A_t$ and future frames of every stream, including the future grounding maps $\mathbf{G}^{+}_t$. \textcolor{gray}{Grey} modules are frozen and \textcolor{blue}{blue} modules are trained.
    \emph{Top right:} the active target switches from the bowl to the plate.
    \emph{Bottom right:} attention mask}
    \vspace{-6pt}
  \label{fig:method}
\end{figure*}

\subsection{Problem Formulation}
\Boldstart{Few-shot post-training.}
We consider the post-training of a world-action models (WAM) when each new task comes with only $K$ demonstrations, far fewer than the $N$ per task of standard post-training ($K \ll N$).
Specifically, we study two regimes: one-shot ($K=1$) and few-shot ($K=5$). 
The goal is a policy that completes each task reliably despite this small data budget. 
At time $t$, a WAM receives RGB observations $o_t$, additional visual inputs $\mathbf{V}_t$ (pointmap and DINO features), the robot state $q_t$, and the instruction $\ell$. It predicts an action chunk $A_t=(a_t,\ldots,a_{t+H-1})$ of horizon $H$ together with future visual streams $\mathbf{V}^{+}_t$, comprising future RGB and the future counterparts of $\mathbf{V}_t$.
We propose interaction grounding, a signal that identifies the target of the current interaction, and use it on both sides of this prediction. As an input, the model receives a grounding map $G_t$ (Sec.~\ref{sec:interaction-grounding}); as an output, it predicts future grounding maps $\mathbf{G}^{+}_t$, at the same frames as $\mathbf{V}^{+}_t$.
We denote the full context by $c_t= (o_t,\mathbf{V}_t,q_t,\ell,G_t$),\ and model the joint distribution of actions and future streams as  
\begin{equation}
p_\theta\!\left(A_t,\mathbf{G}^{+}_t,\mathbf{V}^{+}_t\mid c_t\right).
\label{eq:grounded-joint-model}
\end{equation}

\Boldstart{Flow-matching preliminaries.}
We generate all outputs by conditional flow matching~\cite{lipman2023flow,liu2023rectified}. Let $x$ be a clean sample, $c$ its context, and $\epsilon\sim\mathcal{N}(0,I)$ be Gaussian noise. We write $\tau\in[0,1]$ for flow time and denote $t$ as the control timestep. Flow time interpolates between noise and the clean sample as
\begin{equation}
\begin{aligned}
x^\tau&=(1-\tau)\epsilon+\tau x.
\end{aligned}
\label{eq:flow-path}
\end{equation}
We train a velocity field $v_\theta$ to predict the direction from noise to the clean sample as
\begin{equation}
\mathcal{L}_{\mathrm{FM}}=\mathbb{E}_{x,c,\epsilon,\tau}\!\left[\left\|v_\theta(x^\tau,\tau;c)-(x-\epsilon)\right\|_2^2\right].
\label{eq:flow-matching}
\end{equation}
At inference, we start from noise and integrate the learned velocity field $v_\theta$ from $\tau=0$ to $1$ with $T$ Euler steps. We apply this objective to each output of \cref{eq:grounded-joint-model}. The visual streams, including grounding share one noise schedule and and actions use another; details are in the supplementary.

\subsection{Interaction Grounding}
\label{sec:interaction-grounding}
We represent interaction grounding at time $t$ by a grounding map $G_t$, computed from the mask $M_t$ of the active target, i.e., the target of the current interaction. 
Constructing the map takes two steps: selecting the active target as the task progresses (temporal grounding), and encoding its mask as a spatial map (spatial grounding). 



\Boldstart{Temporal grounding.}
A manipulation task comprises a sequence of interactions, each with its own target. Marking all targets simultaneously specifies where they are, but not which one is relevant at the current step. We therefore mark only the active target, whose mask $M_t$ is provided by a \emph{grounding source}.
For example, in pick-and-place, the source returns the mask of the object until it is grasped and of the destination afterwards (\cref{fig:method}, top right). The source is either an oracle that reads simulator state or an estimator which infers it from the observations so far and the instruction without privileged information (\cref{sec:grounding-annotation}). 



\Boldstart{Geometry-anchored spatial grounding.}
A binary mask indicates only whether a pixel belongs to the active target. Being piecewise constant, it does not encode how far a pixel is from the target. We anchor the grounding map in the target's geometry with a signed distance field (SDF). Let $D_t(p)$ be the Euclidean distance in the image plane from pixel $p$ to the boundary of $M_t$, taken as positive inside the target and negative outside. The grounding map is
\begin{equation}
G_t(p)=\begin{cases}
+\sqrt{\min\!\big(D_t(p)/R_{\mathrm{in}},\,1\big)}, & p\in M_t,\\[2pt]
-\sqrt{\min\!\big(-D_t(p)/R_{\mathrm{out}},\,1\big)}, & p\notin M_t,
\end{cases}
\label{eq:grounding-sdf}
\end{equation}
with $R_{\mathrm{in}}=0.1\,W$ and $R_{\mathrm{out}}=W$ where $W$ is the image width. 
Dividing each distance by its radius and clipping at 1 normalizes the map to $[-1,1]$, the input range of the video VAE, and the square root increases it resolution near the boundary. As the exterior radius spans the image, the map varies at every pixel: each pixel encodes how far it is from the target, and not only whether it lies on it. \Cref{sec:exp:param} compares the SDF with other distance-based maps.

\subsection{Grounded Action and Future Prediction}
\label{sec:grounded-prediction}
Grounding plays two roles in the model (\cref{fig:method}): the current map $G_t$ guides action generation toward the active target, and the predicted future maps $\mathbf{G}^{+}_t$ expose the target's anticipated evolution.


\Boldstart{Grounding stream.}
\cref{fig:method} shows our proposed method. Building on the multi-stream WAM Flex-$\pi$~\cite{flexpi}, we implement interaction grounding as an additional visual stream, temporally aligned with the RGB and the streams of $\mathbf{V}_t$. The grounding map of each camera view is encoded by the frozen video VAE of the RGB stream and tokenized by a stream-specific patch embedding. The tokens of the current map are noise-free and serve as conditioning; those of the two future maps are generated, with a stream-specific output head predicting their velocity~(\cref{eq:flow-matching}).

\Boldstart{Coupling with actions.}
 The future maps are denoised jointly with the actions and the other future streams. At each denoising step, action tokens attend to the grounding tokens of the current and future maps, in the same way as to the other visual streams. The attention is one-way: visual tokens and grounding do not attend to action tokens (\cref{fig:method}, bottom right). The actions thus have access to where the active target is and to where the model predicts it will be.

\begin{figure*}[t]
  \centering
  \includegraphics[width=\textwidth]{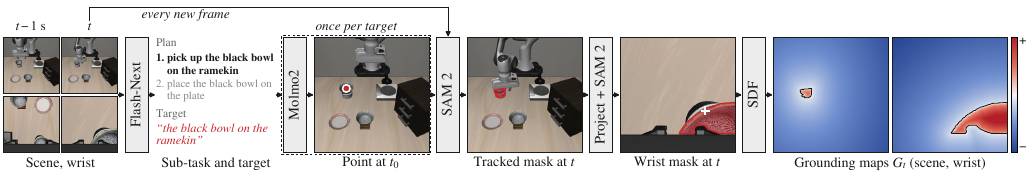}
  \caption{\textbf{Grounding estimator on a recorded LIBERO episode}. Flash-Next splits the instruction into a plan once, then names the active sub-task and its target from the current and earlier views. When the target changes (time $t_0$), Molmo2 point at the named target to start a SAM~2 mask (dashed), which is tracked to the current time $t$. The scene mask is projected into the cross view (cross) to prompt the wrist mask, and both encoded as signed distance fields $G_t$ (positive inside the target). Grey boxes are frozen models; the target is drawn in red. 
  \vspace{-6pt}
  }
  \label{fig:streaming_grounding}
\end{figure*}

\subsection{Training and Inference}
\label{sec:training-inference}
\Boldstart{Training.}
We post-train all streams jointly on the $K$ demonstrations per task with
\begin{equation}
\mathcal{L}=\lambda_A\mathcal{L}_A+\lambda_G\mathcal{L}_G+\lambda_V\mathcal{L}_V,
\label{eq:joint-training-objective}
\end{equation}
where $\mathcal{L}_A$, $\mathcal{L}_G$, $\mathcal{L}_V$ denote the flow matching loss of \cref{eq:flow-matching} applied, respectively, to the action chunk $A_t$, the future grounding maps $\mathbf{G}^{+}_t$, and the other future streams $\mathbf{V}^{+}_t$, the last summed over RGB, DINO and pointmap streams. We set all weights to $1$. 

\providecommand{\methodTrainingReference}{Full architectural and training details are given in the supplementary material.}
\Boldstart{Inference.}
At each policy call, the grounding source (\cref{fig:streaming_grounding}) provides the current map $G_t$ of each camera view. The future maps are generated by the model together with the action chunk in all our experiments, and are never supplied. We keep the grounding stream active in all experiments. \methodTrainingReference{}

\subsection{Training-free Grounding Estimator}
\label{sec:grounding-annotation}
\Cref{fig:streaming_grounding} shows our training-free grounding estimator of the active target (\cref{sec:interaction-grounding}), which composes three pretrained foundation models.
A vision-language model (VLM) decomposes the instruction into an ordered plan of subtasks, each with a named target. During the episode, it receives the plan, the current and earlier views, and its previous prediction, and returns the subtask in progress; whose target is the active target. When the active target changes, a pointing model localizes it in the scene view, and the resulting point prompts a video segmentation model that tracks its mask over the subsequent frames. The wrist view is handled by reprojection instead of tracking: the scene mask is lifted to 3D using depth and reprojected into the wrist view, and after occluded points are discarded, the visible point nearest to their centroid prompts the segmentation model. We
use Qwen3.8-Flash-Next~\cite{qwen38flashnext} as the VLM, Molmo2~\cite{molmo2} for pointing and SAM~2~\cite{sam2} for segmentation.

For training, the estimator annotates the demonstration offline, aligning each change of active target to the gripper closing or opening completing the subtask. At inference, it uses only observations up to the current timestep. Runtime details and comparisons with alternative VLMs are given in the supplementary material.

\section{Experiments}
\label{sec:experiments}

\subsection{Experimental setup}\label{sec:exp:setup}
\Boldstart{Benchmarks.}
We evaluate \ourmethod on two benchmarks and a real robot. On \textbf{LIBERO}~\cite{liu2023libero}, with 40 single-arm tasks in four suites, we post-train with one demonstration per task (one-shot), five demonstrations per task (five-shot), and the full training set. All ablations are one-shot.
On \textbf{RoboTwin}~\cite{robotwin2} with $47$ bimanual tasks, we evaluate one-shot and five-shot policies in clean scenes, in-distribution and held-out set. In the \textbf{real world}, we evaluate one-shot policies on a bimanual TRLC-DK1 arm~\cite{trlcdk1}. Per-task results and additional results on LIBERO-Plus, randomized RoboTwin and real-world are in the supp. material.

\Boldstart{Baselines.}
On \textbf{LIBERO}, we compare \ourmethod with representative VLAs (SmolVLA~\cite{smolvla}, $\pi_0$~\cite{pi0}, $\pi_{0.5}$~\cite{pi05}, EO-1~\cite{eo1}, and FOCA~\cite{foca}, the last proposed for few-shot adaptation) and WAMs (FastWAM~\cite{fastwam} and Flex-$\pi$~\cite{flexpi}). 
FastWAM and Flex-$\pi$ are initialized from video-pretrained weights (Wan-2.2-5B), 
whereas Flex-$\pi^\dagger$ is additionally pretrained in AGIBOT World-Beta; unless otherwise specified, \ourmethod shares the initialization of Flex-$\pi^\dagger$. We post-train all one-shot baselines ourselves with their officially released recipes, and report published results where available in the five-shot and full-data settings. On \textbf{RoboTwin}, we compare with $\pi_{0.5}$ and Flex-$\pi^\dagger$, the strongest one-shot baselines on LIBERO among VLAs and WAMs, respectively. In the \textbf{real-world} evaluation, we compare with Flex-$\pi^\dagger$, the stronger of the two on both benchmarks. The supplement details the training and evaluation protocols in \cref{sec:supp-implementation} and reports additional results in \cref{sec:supp-results}.



\Boldstart{Grounding source.}
Unless otherwise stated, simulation experiments use oracle grounding from simulator-provided target masks. We use \ourmethodest{} to denote the variant that estimates the active target from the instruction and camera observations (\cref{sec:grounding-annotation}). We report results with estimated grounding on LIBERO in \cref{tab:spatial-fields-draft}C and on the other benchmarks in the supplement. All real-robot experiments use estimated grounding.

\subsection{LIBERO}\label{sec:exp:libero}
\subsubsection{Effect of the demonstration budget}\label{sec:exp:libero:main}

\providecommand{\TODO}[1]{\textbf{\color{red}[TODO: #1]}}   
\definecolor{qualgreen}{HTML}{008300}
\begin{figure}[t]
  \centering
  \includegraphics[width=\columnwidth]{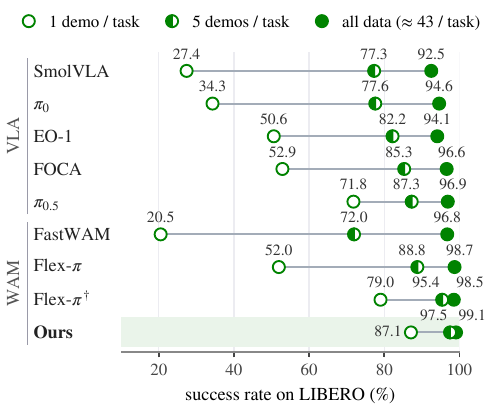}
  \caption{\textbf{LIBERO success under 1-shot, 5-shot and full training data budget.}
    \ourmethod achieves the highest success in all three settings, with the largest margin in the one-shot setting (87.1\% vs. 79.0\% for the strongest baseline). $^\dagger$Flex-$\pi$ variant additionally pretrained on robot data; Ours shares this initialization.
    \vspace{-12pt}
    }
  \label{fig:data_regimes}
\end{figure}


\cref{fig:data_regimes} compares \ourmethod with strong baselines under three demonstration budgets. In the one-shot setting, \ourmethod achieves 87.1\% success, surpassing the strongest VLA, $\pi_{0.5}$ and the few-shot method FOCA by 21.3\% and 64.7\% in relative terms, respectively. Notably, interaction grounding remains beneficial on top of large-scale robot pretraining: under the same robot-pretrained initialization, \ourmethod outperforms Flex-$\pi^{\dagger}$ by a relative 10.3\%, demonstrating that the two are complementary. Moreover, one-shot \ourmethod nearly matches the five-shot performance of video-pretrained Flex-$\pi$'s 88.8\% success. In the five-shot and full-data settings, \ourmethod continues to outperform all compared methods, indicating that the benefit of interaction grounding persists as more demonstrations become available.



\subsubsection{Interaction grounding versus robot pretraining}\label{sec:exp:interac_grounding_vs_robot_pretrain}

\Cref{fig:teaser}b breaks down failures on one-shot LIBERO across 400 trials per model. With video initialization alone, interaction grounding improves success from $52.8\%$ to $77.2\%$, close to the 80\% achieved by robot-pretraining alone. 
More specifically, our proposed prior reduces target-selection failures from 13.8\% to 1.8\%, and execution failures by more than a third (\cref{fig:teaser}b). The prior therefore improves not only what the policy acts on, but also how it acts. We attribute the latter to the \emph{spatial} content of the grounding map: beyond identifying the target, the SDF localizes it and encodes the distance of every pixel to its boundary, which supports reaching and grasping. This is consistent with the gain of the SDF over a binary mask of the same target (\cref{tab:spatial-fields-draft}A). Moreover, our proposed interaction grounding also complements robot pretraining, reducing the one-shot failure rate from 20\% to 12\%, a 40\% relative reduction.

\subsubsection{Comparison with Mask-WAM}\label{sec:exp:libero:maskwam}
Mask-WAM~\cite{maskwam} receives a first-frame mask of the task-relevant objects and predicts their future masks. \ourmethod{} receives a grounding map of the active target at each policy call and predicts future grounding maps jointly with actions. Under matched conditions, \ourmethod{} achieves 74.8\% mean success on one-shot LIBERO, exceeding Mask-WAM by 10.3 percentage points (\cref{tab:main-maskwam}).

\begin{table}[t]
  \centering\footnotesize
  \setlength{\tabcolsep}{3pt}
  \caption{\textbf{One-shot LIBERO comparison with Mask-WAM.} Success rate (\%) over 10 rollouts per task after training on the same 40 demonstrations. All models use video-pretrained weights. The final two rows also use robot pretraining. $^{\ast}$Estimated grounding. All other rows use simulator-provided masks. Long denotes LIBERO-10.}
  \label{tab:main-maskwam}
  \begin{tabular*}{\columnwidth}{@{}l@{\extracolsep{\fill}}crrrrr@{}}
    \toprule
    Method & Pointmap & Spatial & Object & Goal & Long & Avg. \\
    \midrule
    \multicolumn{7}{@{}l}{\textit{Matched comparison with Mask-WAM}} \\
    Mask-WAM & $\times$ & 76.0 & 78.0 & 59.0 & 45.0 & 64.5 \\
    \ourmethod & $\times$ & 83.0 & 92.0 & 79.0 & 45.0 & 74.8 \\
    \midrule
    \multicolumn{7}{@{}l}{\textit{Additional Spotlight-WAM configurations}} \\
    \ourmethod & \checkmark & 82.0 & 94.0 & 77.0 & 56.0 & 77.2 \\
    \ourmethod & \checkmark & 85.0 & 99.0 & 91.0 & 77.0 & 88.0 \\
    \ourmethodest & \checkmark & 83.0 & 96.0 & 91.0 & 71.0 & 85.2 \\
    \bottomrule
  \end{tabular*}
\end{table}

\subsubsection{Ablation study}\label{sec:exp:libero:ablation}\label{sec:exp:libero:analysis}
\setcounter{table}{2}
\providecommand{\ms}[2]{$#1_{\pm #2}$}
\begin{table}[t]
  \centering\footnotesize
  \setlength{\tabcolsep}{3pt}
  \caption{\textbf{Effect of target selection with binary-mask grounding on one-shot LIBERO.} Both grounded conditions use binary masks that track target motion. All-target grounding marks all task-relevant targets throughout the episode, whereas active-target grounding updates the selected target as the interaction progresses. 
  }
  \label{tab:target-selection}
  \begin{tabular*}{\columnwidth}{@{}l@{\extracolsep{\fill}}lr@{}}
    \toprule
    Grounding condition & Targets marked & Success (\%) $\uparrow$ \\
    \midrule
    No grounding & None & 52.0 \\
    All-target grounding & All task-relevant targets & 61.7 \\
    Active-target grounding & Current interaction target & \textbf{66.0} \\
    \bottomrule
  \end{tabular*}
  \vspace{-10pt}
\end{table}


\begingroup
\begin{table}[t]
  \centering\footnotesize
  \setlength{\tabcolsep}{2pt}
  \caption{\textbf{Ablation of interaction-grounding on one-shot LIBERO.} \textbf{Input}: parameterization of the current grounding map; \textbf{Future}: joint prediction of future grounding maps. \textbf{Pointmap stream}: pointmap input and prediction. \textbf{Initialization}: distinguishes video-only from robot-pretrained weights. All models use RGB and DINO streams, and all grounded rows mark the active target. Masks come from the simulator unless marked \textbf{Est.}.}
  \label{tab:spatial-fields-draft}
  \begin{tabular*}{\columnwidth}{@{}l@{\extracolsep{\fill}}cccr@{}}
    \toprule
    \multicolumn{2}{c}{Grounding prior} & & & \\
    \cmidrule(r){1-2}
    Input & Future & \shortstack{Pointmap\\stream} & Initialization & Success (\%) \\
    \midrule
    \multicolumn{5}{@{}l}{\textbf{A. Parameterization of the grounding maps}} \\
    \multicolumn{5}{@{}l}{\textit{Controls and mask reference}} \\
    No grounding & $\times$ & $\times$ & Video & 49.2 \\
    Black map & $\times$ & $\times$ & Video & 48.8 \\
    Target mask & $\times$ & $\times$ & Video & 62.2 \\
    \multicolumn{5}{@{}l}{\textit{Distance map}} \\
    Gaussian (centroid) & $\times$ & $\times$ & Video & 62.8 \\
    Gaussian (region) & $\times$ & $\times$ & Video & 62.5 \\
    SDF (boundary) & $\times$ & $\times$ & Video & 65.0 \\
    \midrule
    \multicolumn{5}{@{}l}{\textbf{B. Joint prediction of future grounding}} \\
    SDF & $\times$ & $\times$ & Video & 65.0 \\
    None & \checkmark & $\times$ & Video & 59.0 \\
    SDF & \checkmark & $\times$ & Video & 74.8 \\
    \midrule
    \multicolumn{5}{@{}l}{\textbf{C. Full model}} \\
    No grounding & $\times$ & \checkmark & Video & 52.8 \\
    SDF & \checkmark & \checkmark & Video & 77.2 \\
    SDF & \checkmark & \checkmark & Robot-pretrained & 88.0 \\
    Est.\ SDF & \checkmark & \checkmark & Robot-pretrained & 85.2 \\
    \bottomrule
  \end{tabular*}
  \vspace{-12pt}
\end{table}
\endgroup

We next examine which components of interaction grounding contribute to one-shot performance on LIBERO.

\Boldstart{Selection of the active target.}
\cref{tab:target-selection} compares grounding conditions with the pointmap stream enabled, and shows that identifying which target to act on matters beyond localizing the task-relevant objects. Marking all task-relevant targets with binary masks improves one-shot success from 52.0\% to 61.7\%, and marking only the active target further increases it to 66\%, with a 7\% relative gain. The gap of active-target grounding is consistent without the pointmap stream (49.2\% to 62.2\%, \cref{tab:spatial-fields-draft}A).

\definecolor{qualblue}{HTML}{1F62C4}\definecolor{qualred}{HTML}{D0342C}\definecolor{qualgreen}{HTML}{008300}
\begin{figure*}[!t]
  \centering
  \begin{subfigure}{\textwidth}
    \includegraphics[width=\textwidth]{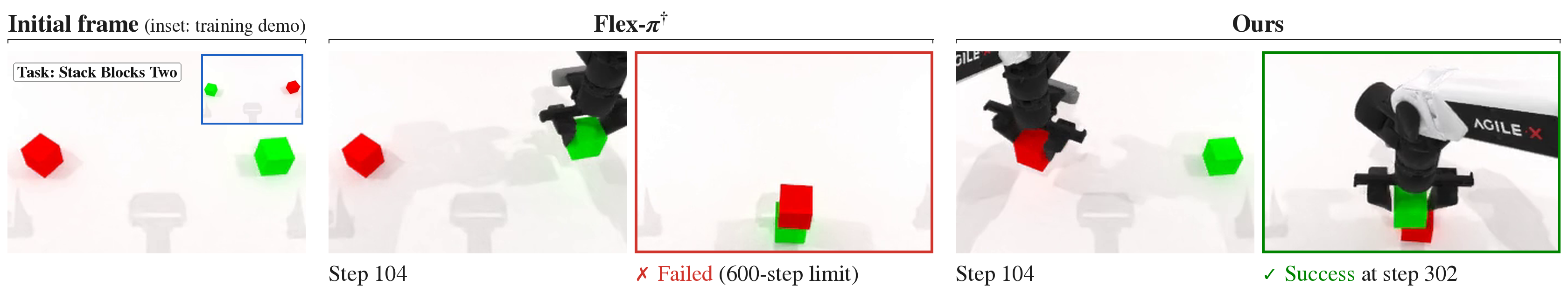}
    \caption{Stack Blocks Two: ``Use the left arm to move red block to the center, then set the right arm and stack green block on red block.''}
    \label{fig:robotwin-qual-stack}
  \end{subfigure}
  \par\smallskip
  \begin{subfigure}{\textwidth}
    \includegraphics[width=\textwidth]{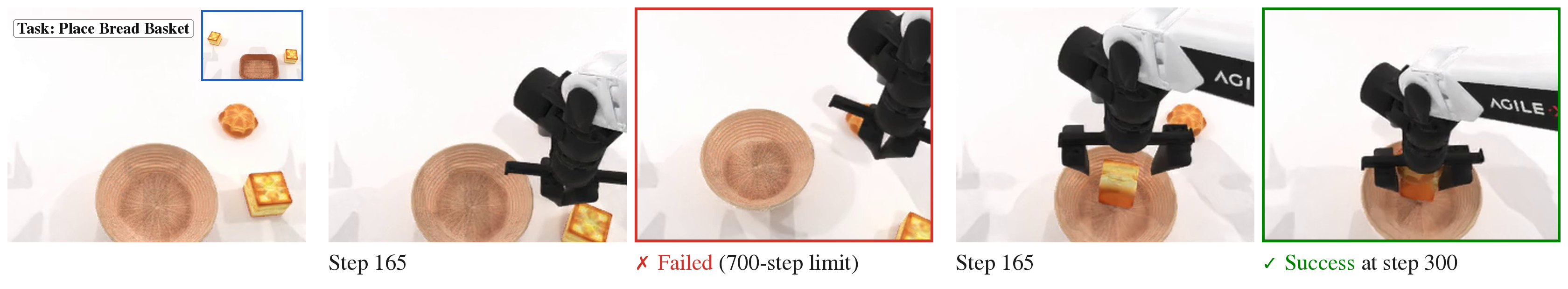}
    \caption{Place Bread Basket: ``Use the right arm to pick up the braided top round bread and the rectangular bread loaf, then place them in the beige breadbasket.''}
    \label{fig:robotwin-qual-bread}
  \end{subfigure}
  \caption{\textbf{One-shot generalization on RoboTwin.} Held-out scenes differ from the single training demonstration in object identity, color, orientation, and layout, with varying combinations across tasks. \textcolor{qualblue}{Blue-bordered} insets show the training scenes; \textcolor{qualred}{red}/\textcolor{qualgreen}{green} borders indicate failure/success. \subref{fig:robotwin-qual-stack} When the cubes swap sides, Flex-$\pi^{\dagger}$ reverses the stack, while \ourmethod stacks correctly. \subref{fig:robotwin-qual-bread} \ourmethod completes placement despite changes in objects and layout, while Flex-$\pi^{\dagger}$ fails. Across the 50 held-out seeds per task, \ourmethod improves success over Flex-$\pi^{\dagger}$ by \textbf{187\% relatively on block stacking} (86\% vs. 30\%)  and \textbf{92\% on bread placement} (46\% vs. 24\%). 
  \vspace{-6pt}
  }
  \label{fig:robotwin-qual}
\end{figure*}

\Boldstart{Parameterization of the grounding map.}\label{sec:exp:param}
\cref{tab:spatial-fields-draft}A fixes the active target and only varies the parameterization of the grounding map. We compare a binary mask with three families of distance-based maps that differ in what they are anchored to. Centroid-anchored Gaussians discard the shape of the target, region-anchored maps decay outside the target but are constant in its interior, and the boundary-anchored SDF measures the distance to the target boundary on both sides, preserving the shape while remaining informative in the interior. A binary mask improves one-shot success from 49.2\% to 62.2\%, whereas an all-black-map (48.8\%) performs on par with the ungrounded model, confirming that the gain is attributable to the target information and not to the additional input stream. Among all parameterization, the SDF achieves the highest success (65.0\%), a 4.5\% relative improvement over the binary mask, and is adopted in all subsequent experiments. Exact definitions and additional results are provided in the supplementary material.

\Boldstart{Prediction of future grounding.}
\cref{tab:spatial-fields-draft}B isolates the two roles of the grounding map. As an input alone, the SDF improves one-shot success from $49.2\%$ to $65\%$; as a prediction target alone, to $59\%$. Combining both yields a $15.1\%$ relative gain over the input-only model, at no additional cost at execution. The benefit carries over to the full model (\cref{tab:spatial-fields-draft}) under both video-pretrained (52.8\% to 77.2\%) and achieves 88\% with robot-pretrained initialization.


\subsubsection{Estimated grounding and robustness}\label{sec:exp:libero:estimated}
\Boldstart{Estimated grounding.}
\cref{tab:spatial-fields-draft}C replaces the oracle masks with our training-free estimator (\cref{sec:grounding-annotation}), both for annotating the training data and at execution. \ourmethod achieves 85.2\% success, within 2.8 points of oracle grounding (88\%) and 6.2 points above the ungrounded model (79\%), showing that proposed estimator retains most of the benefit of roacle grounding. The gain holds across three different sets of one-shot demonstrations, on which \ourmethod with estimated grounding averages 84.3\% against 79.8\% for Flex-$\pi^{\dagger}$ (see the supplementary material).

\begin{figure*}[t]
  \centering
  \includegraphics[width=\linewidth]{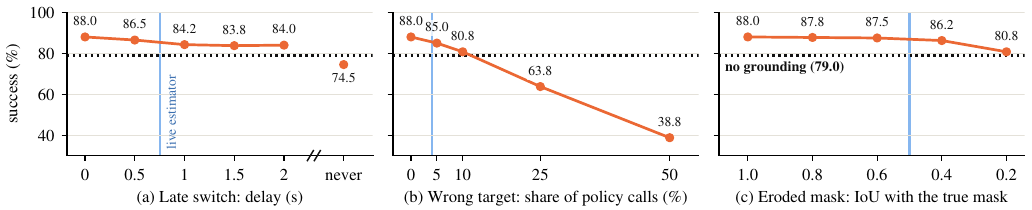}
  \caption{\textbf{Robustness to grounding errors.} One-shot success on LIBERO when the oracle's grounding map is perturbed at test-time in one of three ways: (a) the switch to the next target is delayed (``never'': the map stays on the first target), (b) a wrong object is marked on a fraction of policy calls, (c) the target mask is  eroded to a fraction of its area. The black dotted line is the model without grounding (79.0), and the blue lines mark the median error of our estimator (\cref{fig:streaming_grounding}).
    \vspace{-10pt}
    }
  \label{fig:perturbation}
\end{figure*}

\Boldstart{Robustness to grounding errors.}
\cref{fig:perturbation} plots one-shot success rate when the oracle grounding maps is synthetically perturbed at test time, with blue lines denoting the median error of our estimator. %
The policy degrades gracefully under delayed switching~(a) and mask erosion~(c), retaining at least $83.8\%$ for delays up to $2$s and $86.2\%$ at an IoU of 0.4. It is more sensitive to incorrect targets, dropping to $80.8\%$ when 10\% of the policy calls are perturbed and below the ungrounded model (79\%) at higher rates (b). For each perturbation in isolation, the success rate at the median error of our estimator remains above $84\%$.

\subsubsection{Generalization and attention analysis}\label{sec:exp:libero:analysis}

\Boldstart{Generalization across backbones.}
We investigate whether the benefit of interaction grounding extends beyond our instantiation by applying it to FastWAM. Interaction grounding improves the one-shot success rate of FastWAM from 20.2\% to 52.2\%, indicating that prior is agnostic to architecture choice.

\begin{figure}[b]
  \centering
  \includegraphics[width=\linewidth]{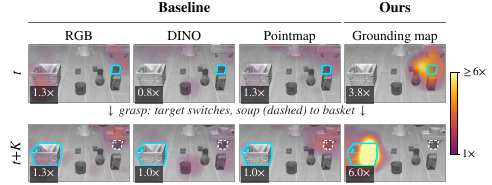}
  \caption{\textbf{Action-token attention when the target swiches.} Before ($t$) and after ($t{+}K$) grasping the soup, attention to our grounding tokens shifts from the soup to the basket, while the baseline's RGB, DINO, and pointmap attention shows weaker target focus: RGB and pointmap attention favour moving arm. \textcolor{cyan}{Cyan}: active target; dashed white: previous target.
  \vspace{-10pt}
  }
  \label{fig:attn_switch}
\end{figure}

\Boldstart{Inference without future prediction.}
We further evaluate \ourmethod in the action-only mode, in which the model is deployed as VLA and generates no future streams (details in the supplementary materials). In this mode, interaction grounding improves the success rate from $55.8\%$ to $77.1\%$ under the same robot-pretrained initialization. Notably, this is within $3.0$ points of the ungrounded model with \emph{full future generation} (79\% \cref{fig:data_regimes}), indicating that interaction grounding largely compensates for the absence of test-time future generation.

\Boldstart{Interaction grounding through the lens of attention.} \cref{fig:attn_switch} examines how interaction grounding changes the policy's attention. We visualize attention from action queries to different input modalities. In the baseline, no input stream singles out the target: RGB and pointmap attention tend to favour the moving robot, whereas grounding attention focuses on the current interaction target.

\subsection{RoboTwin}\label{sec:exp:robotwin}
\begin{table}[b]
  \vspace{-6pt}
  \centering\small
  \setlength{\tabcolsep}{3pt}
  \caption{
  \textbf{One-shot \& five-shot success on RoboTwin.} \textbf{Clean ID}: the training scene, with object shifted within a 5\,cm box. \textbf{Clean held-out}: 50 unseen scenes per task with unseen instructions. }
  \label{tab:robotwin-main}
  \begin{tabular*}{\columnwidth}{@{}l@{\extracolsep{\fill}}rrrr@{}}
    \toprule
    & \multicolumn{2}{c}{One-shot} & \multicolumn{2}{c}{Five-shot} \\
    \cmidrule(lr){2-3}\cmidrule(l){4-5}
    Method &  \shortstack{Clean\\ID} & \shortstack{Clean\\held-out} &  \shortstack{Clean\\ID} & \shortstack{Clean\\held-out} \\
    \midrule
    $\pi_{0.5}$ & 64.0 & 23.1 & 67.7 & 46.4 \\
    Flex-$\pi^{\dagger}$ & 82.8 & 36.5 & 91.3 & 74.5 \\
    \textbf{\ourmethod} & 86.8 & 41.4 & 92.6 & 79.3 \\
    \bottomrule
  \end{tabular*}
\end{table}

\Boldstart{In-distribution performance.}
\Cref{tab:robotwin-main} reports one-shot and five-shot success on RoboTwin~\cite{robotwin2}. This in-distribution set perturbs the demonstrated scene: each object is translated in the table plane by the difference between two points sampled uniformly from a $5\times5$\,cm box, while the scene composition and object orientations are kept. With one demonstration, \ourmethod improves one-shot success over Flex-$\pi^{\dagger}$ by \textbf{4.8\% relatively}. With five, the gap narrows to 1.4\%, as both models exceed 91\%.


\Boldstart{Held-out generalization.}
RoboTwin's clean held-out set changes the scene layout, instruction wording, object identity, color, arm assignment, and object orientation. The gain is larger here: 13.4\% relatively with one demonstration and $6.4\%$ with five. It is larger on  multi-step than on single-step tasks (20\% versus 7\%) and largest on the four stacking tasks (89\%), where successive interactions make target selection matter most. \Cref{fig:robotwin-qual}a shows an example of stacking task: when the cube swaps sides, \ourmethod stacks them in the correct order, whereas repeats the demonstration's arm order and reverses the stack.


\subsection{Real-world manipulation}\label{sec:exp:real}

\Boldstart{In-domain evaluation.}
We post-train each policy on $20$ \emph{bimanual} two-stage tasks with one demonstration per task, and evaluate a subset of them on the TRLC-DK1 robot, using 10 trials per task under medium and large perturbations of the initial scene. \ourmethod improves the success rate (both stages completed) over Flex-$\pi^{\dagger}$ from 33.3\% to 56.7\%, and the progress rate (fraction of stages completed) from 51.7\% to 75.0\%. Per-task results and the evaluation protocol are provided in the supplementary material.

\Boldstart{OOD generalization.}
\Cref{fig:teaser}d evaluates OOD generalization on the real robot, where the test instruction replaces the demonstrated green cube and cyan plate with an \emph{unseen red cube and red plate}. Flex-$\pi^{\dagger}$ still picks up the green cube, repeating the trajectory learned from the training demonstration, completing \emph{none of the ten} trials. \ourmethod moves the red cube and completes \textbf{all ten}. More qualitative results are provided in the supplementary.

\section{Conclusion}
\label{sec:conclusion}
We present interaction grounding, a prior that makes explicit what a policy should act on. A grounding map marks the active target of the current stage, and serves as an input and a prediction target of a WAM. Our analysis shows that one-shot policies fail not only on how to act, but on what to act on, and that supplying the target is worth about as much as large-scale robot pretraining, and complementary to it. The benefit holds on a different backbone, without future prediction at inference, and on unseen objects on a real robot. These results suggest that, when demonstrations are scarce, what to act on is better supplied than learned.

\Boldstart{Limitations.}
The estimator adds runtime overhead. Most of the runtime is spent in the VLM, which reasons at length before each answer. Shortening this reasoning, using a more lightweight VLM, and running the estimator asynchronously are left to future work.
{
    \small
    \bibliographystyle{ieeenat_fullname}
    \bibliography{main}
}

\clearpage\global\insupptrue


\end{document}